\documentclass[11pt]{article}

\usepackage[preprint]{acl}

\usepackage{times}
\usepackage{latexsym}
\usepackage[scaled=0.9]{helvet}%
\usepackage[T1]{fontenc}
\usepackage[utf8]{inputenc}
\usepackage{microtype}
\usepackage{graphicx}
\usepackage{booktabs}
\usepackage{amsmath}
\usepackage{tikz}
\usetikzlibrary{arrows.meta}
\definecolor{cText}{HTML}{257DE0}
\definecolor{cVideo}{HTML}{F47230}
\definecolor{cBoth}{HTML}{00B894}
\definecolor{cNone}{HTML}{9A9A9A}
\definecolor{cObj}{HTML}{F2A600}
\definecolor{cMove}{HTML}{E24D8B}
\definecolor{cGoal}{HTML}{6A4CE2}
\definecolor{cA}{HTML}{6A4CE2}
\definecolor{cB}{HTML}{F2A600}
\definecolor{cInk}{HTML}{191919}
\definecolor{cSub}{HTML}{666666}
\definecolor{cAxis}{HTML}{C2C2C2}
\definecolor{cGrid}{HTML}{E7E7E7}
\newcommand{\hlstrut}{\rule[\dimexpr-0.22em-1pt\relax]{0pt}{\dimexpr0.98em+2pt\relax}}
\newcommand{\hl}[2]{{\setlength{\fboxsep}{1pt}\colorbox{#1!25}{\rule[-0.22em]{0pt}{0.98em}#2}}}

\makeatletter
\newcommand{\signed}[1]{\signed@#1\relax}
\def\signed@#1#2\relax{\ifx#1-$-$#2\else\ifx#1+$+$#2\else#1#2\fi\fi}
\makeatother
\newcommand{\example}[1]{\textit{#1}}

\title{Teaching World Action Models to Put the Future into Words}

\author{Chongkei Chang \and Zhidong Deng\thanks{Corresponding author.} \\
  Department of Computer Science and Technology, THUAI, \\
  Tsinghua University, Beijing 100084, China}

\begin{document}
\maketitle

\begin{abstract}
World action models take the current observation and a language instruction and jointly predict the future and the robot's actions, using the predicted future to guide what the robot does.
Existing models almost always express this future as video, while language serves mainly as the input instruction.
However, video shows what the future looks like without saying what happens in it.
We propose to let world action models express the future as text, describing how the world may change over the next moment, such as which object is about to be picked up or put down, and where it is heading.
We annotate robot recordings with about 1.78 million such descriptions and train the model to express the future as text.
On the 120 tasks of RoboLab, text alone raises the success rate by 8.2 percentage points over predicting no future, reaching 70\% of the gain from video, and on tasks that test semantic understanding it is as effective as video.
Expressing the future as both video and text raises the success rate by another 5.0 percentage points over video alone.
These results indicate that showing the future is not the same as putting it into words, and that language in world action models is no longer just the input instruction but can also become the way the model understands the future.
\end{abstract}

\section{Introduction}

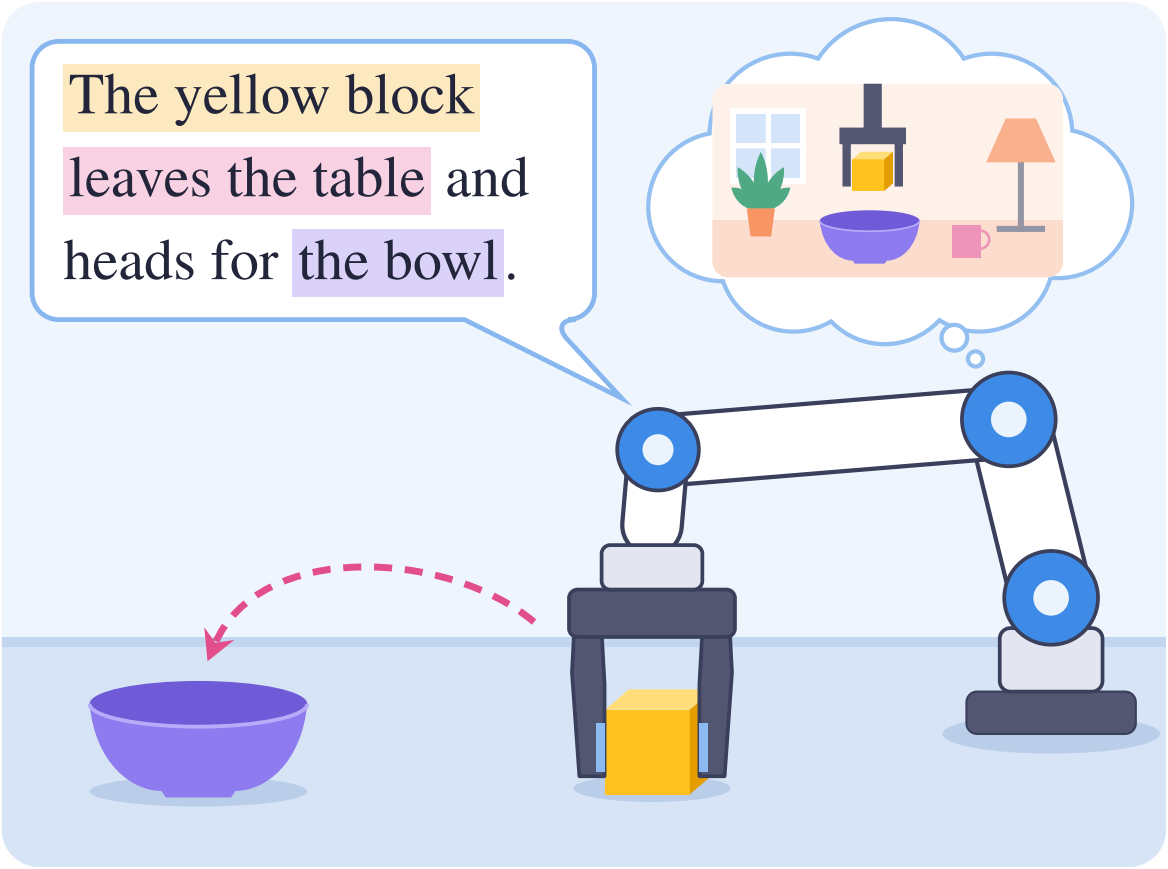
\begin{figure}[t]
\centering
\definecolor{cWant}{HTML}{2A9D6E}\definecolor{cWantD}{HTML}{1E7D56}\definecolor{cWantL}{HTML}{5CC79B}
\definecolor{cSaid}{HTML}{F0AE00}
\definecolor{cBan}{HTML}{FFCF33}\definecolor{cBanD}{HTML}{E9A800}\definecolor{cBanL}{HTML}{FFE68A}\definecolor{cTip}{HTML}{7A5520}
\definecolor{cInk}{HTML}{23263B}\definecolor{cSub}{HTML}{6B6B7B}
\definecolor{cSky}{HTML}{F3F1FB}\definecolor{cTab}{HTML}{DFD9F2}\definecolor{cTabE}{HTML}{CFC7EA}\definecolor{cSh}{HTML}{B7AEDB}
\definecolor{cArm}{HTML}{FFFFFF}\definecolor{cArmS}{HTML}{E3E5F0}\definecolor{cLine}{HTML}{3A3F5C}\definecolor{cJoint}{HTML}{7566E0}
\newcommand{\ball}[3]{\begin{scope}[shift={(#1,#2)},scale=#3]
  \begin{scope}\clip (0,0) circle [radius=1]; \fill[cWant] (0,0) circle [radius=1]; \fill[cWantD,opacity=0.55] (-1.3,-1.3) -- (1.3,-1.3) -- (1.3,1.3) .. controls (1.0,-0.2) and (0.2,-0.95) .. (-1.3,-0.75) -- cycle;\end{scope}
  \fill[white,opacity=0.55,rotate around={35:(-0.38,0.45)}] (-0.38,0.45) ellipse [x radius=0.26,y radius=0.15];
\end{scope}}
\newcommand{\banana}[4]{\begin{scope}[shift={(#1,#2)},rotate=#4,scale=#3,line join=round]
  \fill[cBan] (-1.02,0.50) .. controls (-0.92,-0.32) and (-0.28,-0.66) .. (0.30,-0.58) .. controls (0.72,-0.52) and (1.02,-0.20) .. (1.10,0.28) .. controls (1.10,0.36) and (1.02,0.40) .. (0.95,0.35) .. controls (0.70,0.06) and (0.40,-0.06) .. (0.08,-0.04) .. controls (-0.34,-0.02) and (-0.66,0.20) .. (-0.80,0.56) .. controls (-0.84,0.66) and (-1.01,0.63) .. (-1.02,0.50) -- cycle;
  \fill[cBanD,opacity=0.75] (-1.02,0.50) .. controls (-0.92,-0.32) and (-0.28,-0.66) .. (0.30,-0.58) .. controls (0.72,-0.52) and (1.02,-0.20) .. (1.10,0.28) .. controls (0.90,-0.12) and (0.62,-0.34) .. (0.24,-0.38) .. controls (-0.30,-0.42) and (-0.80,-0.12) .. (-1.02,0.50) -- cycle;
  \draw[cBanL,line width=0.9pt*#3,line cap=round] (-0.70,0.16) .. controls (-0.46,-0.10) and (-0.18,-0.20) .. (0.14,-0.18);
  \fill[cTip] (-1.02,0.50) .. controls (-1.01,0.63) and (-0.84,0.66) .. (-0.80,0.56) -- (-0.79,0.72) .. controls (-0.80,0.80) and (-0.98,0.80) .. (-1.00,0.71) -- cycle;
  \fill[cTip] (1.10,0.28) .. controls (1.10,0.36) and (1.02,0.40) .. (0.95,0.35) .. controls (1.00,0.28) and (1.04,0.24) .. (1.085,0.20) -- cycle;
\end{scope}}
\newcommand{\gripper}[4]{\begin{scope}[shift={(#1,#2)},scale=#3,line join=round,line width=0.7pt]
  \foreach \s in {-1,1}{
    \filldraw[fill=cLine!88,draw=cLine] (\s*#4,0) -- (\s*#4,0.62) -- (\s*0.34,0.98) -- (\s*0.52,1.08) -- (\s*#4+\s*0.22,0.70) -- (\s*#4+\s*0.17,0) -- cycle;
    \fill[cJoint!60] (\s*#4,0.03) rectangle (\s*#4+\s*0.055,0.36);}
  \filldraw[fill=cLine!88,draw=cLine,rounded corners=1.6pt] (-0.56,0.94) rectangle (0.56,1.26);
  \filldraw[fill=cArmS,draw=cLine,rounded corners=1.6pt] (-0.34,1.26) rectangle (0.34,1.56);
\end{scope}}
\newcommand{\limb}[3]{\draw[cLine,line width=#2,line cap=round,line join=round] #1; \draw[cArm,line width=#3,line cap=round,line join=round] #1;}
\newcommand{\joint}[3]{\filldraw[fill=cJoint,draw=cLine,line width=0.7pt] (#1,#2) circle [radius=#3]; \fill[white,opacity=0.9] (#1,#2) circle [radius=#3*0.38];}
\newcommand{\cloudpath}{(-1.05,-0.10) circle [radius=0.46] (-0.62,0.36) circle [radius=0.50] (0.02,0.54) circle [radius=0.54] (0.66,0.36) circle [radius=0.50] (1.08,-0.08) circle [radius=0.46] (0.58,-0.42) circle [radius=0.46] (-0.02,-0.50) circle [radius=0.46] (-0.60,-0.42) circle [radius=0.46]}
\newcommand{\thought}[3]{\begin{scope}[shift={(#1,#2)},scale=#3]\draw[cJoint!55,line width=1.6pt] \cloudpath; \fill[white] \cloudpath; \fill[white] (-0.9,-0.4) rectangle (0.9,0.5);\end{scope}}
\newcommand{\puff}[3]{\filldraw[fill=white,draw=cJoint!55,line width=0.8pt] (#1,#2) circle [radius=#3];}
\newcommand{\person}[3]{\begin{scope}[shift={(#1,#2)},scale=#3]\fill[cLine!80] (-0.62,-0.95) .. controls (-0.62,-0.30) and (-0.35,-0.12) .. (0,-0.12) .. controls (0.35,-0.12) and (0.62,-0.30) .. (0.62,-0.95) -- cycle; \fill[cLine!80] (0,0.30) circle [radius=0.36];\end{scope}}
\definecolor{cSky}{HTML}{EFF5FD}\definecolor{cTab}{HTML}{D6E4F6}\definecolor{cTabE}{HTML}{C2D6EF}\definecolor{cSh}{HTML}{A3BDDF}
\definecolor{cJoint}{HTML}{3D8BE6}\definecolor{cText}{HTML}{257DE0}\definecolor{cVideo}{HTML}{F47230}
\definecolor{cObj}{HTML}{F2A600}\definecolor{cMove}{HTML}{E24D8B}\definecolor{cGoal}{HTML}{6A4CE2}
\definecolor{cBlk}{HTML}{FFC21F}\definecolor{cBlkT}{HTML}{FFDE7A}\definecolor{cBlkS}{HTML}{E59E00}
\definecolor{cBowl}{HTML}{8D7BEF}\definecolor{cBowlD}{HTML}{6F5BD8}\definecolor{cBowlL}{HTML}{B7ABFA}
\newcommand{\block}[3]{\begin{scope}[shift={(#1,#2)},scale=#3,line join=round]
  \fill[cBlk] (-0.5,0) rectangle (0.5,1); \fill[cBlkT] (-0.5,1) -- (-0.22,1.24) -- (0.78,1.24) -- (0.5,1) -- cycle; \fill[cBlkS] (0.5,0) -- (0.78,0.24) -- (0.78,1.24) -- (0.5,1) -- cycle;
\end{scope}}
\newcommand{\bowlback}[3]{\begin{scope}[shift={(#1,#2)},scale=#3]\fill[cBowlD] (0,0.86) ellipse [x radius=1,y radius=0.21];\end{scope}}
\newcommand{\bowlfront}[3]{\begin{scope}[shift={(#1,#2)},scale=#3]
  \fill[cBowl] (-1,0.86) .. controls (-0.95,0.32) and (-0.62,0.06) .. (-0.34,0.06) -- (-0.30,0) -- (0.30,0) -- (0.34,0.06) .. controls (0.62,0.06) and (0.95,0.32) .. (1,0.86) arc [start angle=0,end angle=-180,x radius=1,y radius=0.21];
  \draw[cBowlL,line width=1pt*#3] (-1,0.86) arc [start angle=-180,end angle=0,x radius=1,y radius=0.21];
\end{scope}}
\newcommand{\plant}[3]{\begin{scope}[shift={(#1,#2)},scale=#3]\foreach \a/\l in {62/1.05,90/1.25,118/1.05,38/0.8,142/0.8} \fill[cWantL!85!black,rotate around={\a:(0,0.55)}] (0,0.55) .. controls (0.35*\l,0.78) and (0.75*\l,0.72) .. (\l,0.55) .. controls (0.75*\l,0.38) and (0.35*\l,0.32) .. (0,0.55); \fill[cVideo!75] (-0.30,0.6) -- (0.30,0.6) -- (0.22,0) -- (-0.22,0) -- cycle;\end{scope}}
\newcommand{\lamp}[3]{\begin{scope}[shift={(#1,#2)},scale=#3]\fill[cLine!55] (-0.32,0) rectangle (0.32,0.08) (-0.04,0) rectangle (0.04,1.0); \fill[cVideo!55] (-0.20,1.5) -- (0.20,1.5) -- (0.46,0.92) -- (-0.46,0.92) -- cycle;\end{scope}}
\newcommand{\win}[4]{\begin{scope}[shift={(#1,#2)}]\fill[white] (0,0) rectangle (#3,#4); \fill[cJoint!22] (0.04,0.04) rectangle (#3-0.04,#4-0.04); \draw[white,line width=1pt] (#3/2,0) -- (#3/2,#4) (0,#4/2) -- (#3,#4/2);\end{scope}}
\newcommand{\mug}[3]{\begin{scope}[shift={(#1,#2)},scale=#3]\draw[cMove!60,line width=1.4pt*#3] (0.26,0.34) circle [radius=0.17]; \fill[cMove!60] (-0.27,0) rectangle (0.27,0.62);\end{scope}}
\begin{tikzpicture}[x=1cm,y=1cm,text=cInk]
  \begin{scope}
    \clip[rounded corners=7pt] (0,0) rectangle (7.7,5.72);
    \fill[cSky] (0,0) rectangle (7.7,5.72); \fill[cTab] (0,0) rectangle (7.7,1.52); \fill[cTabE] (0,1.46) rectangle (7.7,1.52);
    \fill[cSh,opacity=0.55] (1.30,0.50) ellipse [x radius=0.72,y radius=0.10]; \fill[cSh,opacity=0.55] (4.30,0.52) ellipse [x radius=0.52,y radius=0.09]; \fill[cSh,opacity=0.55] (6.94,0.88) ellipse [x radius=0.72,y radius=0.13];
    \filldraw[fill=cLine!88,draw=cLine,rounded corners=2pt] (6.38,0.88) rectangle (7.50,1.16); \filldraw[fill=cArmS,draw=cLine,line width=0.7pt,rounded corners=2pt] (6.60,1.16) rectangle (7.28,1.58);
    \limb{(6.94,1.80) -- (6.66,2.94)}{16pt}{14.4pt} \limb{(6.66,2.94) -- (4.46,2.76)}{14pt}{12.4pt} \limb{(4.34,2.72) -- (4.30,2.26)}{12pt}{10.4pt}
    \joint{6.94}{1.78}{0.31} \joint{6.66}{2.96}{0.31} \joint{4.34}{2.76}{0.27}
    \bowlback{1.30}{0.46}{0.72}\bowlfront{1.30}{0.46}{0.72}
    \block{4.27}{0.48}{0.56} \gripper{4.30}{0.60}{0.98}{0.32}
    \draw[cMove,line width=1.3pt,dash pattern=on 3.4pt off 2.4pt,-{Stealth[length=5.6pt,width=6pt]}] (3.52,1.62) .. controls (2.95,2.10) and (1.70,2.16) .. (1.36,1.36);
  \end{scope}
  \path[draw=cText!55,fill=white,line width=0.9pt,rounded corners=5pt] (0.20,3.62) -- (0.20,5.46) -- (3.92,5.46) -- (3.92,3.62) -- (3.62,3.62) [sharp corners] -- (4.10,3.10) -- (3.06,3.62) [rounded corners=5pt] -- cycle;
  \node[anchor=west,inner sep=0,align=left,font=\normalsize] at (0.40,4.54) {\hl{cObj}{The yellow block}\\[2pt]\hl{cMove}{leaves the table} and\\[2pt]heads for \hl{cGoal}{the bowl}.};
  \thought{5.86}{4.47}{1.04} \puff{6.30}{3.50}{0.085} \puff{6.44}{3.36}{0.05}
  \begin{scope}
    \clip[rounded corners=3pt] (4.70,3.90) rectangle (7.02,5.18); \fill[cVideo!10] (4.70,3.90) rectangle (7.02,5.18); \fill[cVideo!24] (4.70,3.90) rectangle (7.02,4.28);
    \win{4.82}{4.52}{0.50}{0.50} \lamp{6.74}{4.20}{0.50} \plant{5.02}{4.17}{0.31} \mug{6.38}{4.03}{0.35}
    \bowlback{5.74}{3.99}{0.33}\bowlfront{5.74}{3.99}{0.33} \block{5.73}{4.47}{0.21}
    \begin{scope}[shift={(5.74,4.50)}] \fill[cLine!88] (-0.18,0) rectangle (-0.125,0.30) (0.165,0) rectangle (0.22,0.30) (-0.20,0.28) rectangle (0.24,0.39) (-0.04,0.39) rectangle (0.08,0.8);\end{scope}
  \end{scope}
\end{tikzpicture}%
%
\caption{\textbf{Showing the future is not the same as putting it into words.} The picture in the robot's head has everything in it, the window, the plant, the lamp. The words say only the change, what moves, what it leaves, and where it goes.}
\label{fig:teaser}
\end{figure}

World action models have taught robots to foresee the future.
Given the current observation and a language instruction, they jointly predict what will happen next and how the robot should act, and use the predicted future to guide the actions \citep{ye2026dreamzero,nvidia2026cosmos3,bfl2026flux3action,gupta2026praxis1}.
These models have grown ever more capable, yet the future they see is almost always a video.

However, showing the future is not the same as putting it into words (Figure~\ref{fig:teaser}).
A video renders the entire scene, with the table, the lighting, the background, and every object in it, and the change that really matters is buried among them.
People do not foresee the future this way.
When we see someone reach for a cup, we think that they are about to pick it up, without picturing every detail of the next second.
Language is the tool people use to make a change clear.
It skips everything that stays the same and directly says what happens, as in \example{The yellow block leaves the table and heads for the bowl.}

In robot models, however, language has always been used to say what to do.
It is the instruction that a person gives the model, and it can also be the subtask or the next motion that the model states before acting \citep{belkhale2024rth,zawalski2025ecot,black2025pi05}.
How the world will change next is a question that world action models still leave to images.
What if we let language answer this question?

In this work, we let world action models express the future as text.
The model describes in text how the world may change over the next moment, such as which object is about to be picked up or put down, and where it is heading, and uses this description to guide its actions.
To teach the model to put the future into words, we annotate the robot recordings in DROID \citep{khazatsky2024droid} with about 1.78 million such descriptions.
The future can be shown, it can be put into words, or it can be both.
We compare these options side by side and see clearly what text and video each bring to robots.

On the 120 simulated manipulation tasks of RoboLab \citep{yang2026robolab}, text alone raises the success rate by 8.2 percentage points over predicting no future, reaching 70\% of the gain from video.
Text is as effective as video on tasks that test semantic understanding, while tasks that test spatial relations call for video.
What things are and what happens to them can be put into words, whereas exactly where they are has to be seen.
Although video already shows everything, expressing the future as both video and text still raises the success rate by 5.0 percentage points over video alone, the highest of all models.
On a real robot, the model that does both is again the best, raising the average success rate from 20\% to 80\%.

A video shows the future as it is, whereas language has to choose what to say, how to say it, and in what form to say it.
We change them one at a time to find out which choice really helps the robot, and the answer is clear.
How the text says it hardly matters, as saying it in a different way leaves the success rate almost unchanged.
What the text says does matter, as removing the words for direction lowers it.
Moreover, the future has to be put into words to be useful.
When the same content is given as continuous vectors instead, the model falls back almost to the level of predicting no future.

Together, these findings show that generating ever more realistic video is not the only way to help robots understand the future.
Teaching them to put the coming changes into words is a new path.

Our contributions are as follows.
\begin{itemize}
\item We bring world action models a new way to foresee the future, which is to express it as text. The future can be not only shown but also put into words, and language turns from the instruction that a person gives the model into the way the model itself understands the future.
\item We find that showing the future is not the same as putting it into words. With text alone, the model obtains most of the gain that video brings, and the model that does both performs best. Seeing the future and putting it into words are two complementary abilities.
\item We build a large-scale text dataset that describes the future, with about 1.78 million descriptions of what happens next in robot recordings. Robot data has always told models what to do, and this dataset tells them how the world will change.
\end{itemize}

\section{Related Work}

\paragraph{Foreseeing the future in images.}
Letting a machine imagine the future and then act on it is a long-held dream.
World models can learn to act inside an imagined future \citep{hafner2025dreamerv3} and can generate worlds to interact with \citep{bruce2024genie}.
Robots began early on to plan their actions with predicted images \citep{finn2017visualforesight}.
Later work first generates a video of the task being completed and then obtains actions from it \citep{du2023unipi,jang2025dreamgen,pai2026mimicvideo}, and subsequent work brings video and actions into the same model \citep{zhu2025uwm,zhao2025cotvla}.
Today's world action models stand on pretrained video generation models and generate images and actions together \citep{kim2026cosmospolicy,ye2026dreamzero,nvidia2026cosmos3,nvidia2026gr00t2,bfl2026flux3action,gupta2026praxis1}.
Researchers continue to ask whether the future should be represented by pixels or by internal visual features \citep{assran2025vjepa2,zhou2025dinowm,zheng2025flare,jiang2026rethinking}, and whether it really needs to be generated at execution time \citep{zhou2026testtime}.
This path keeps getting wider, yet along it the future has always been something to see.
We make it something to say as well.

\begin{figure*}[t]
\centering
\input{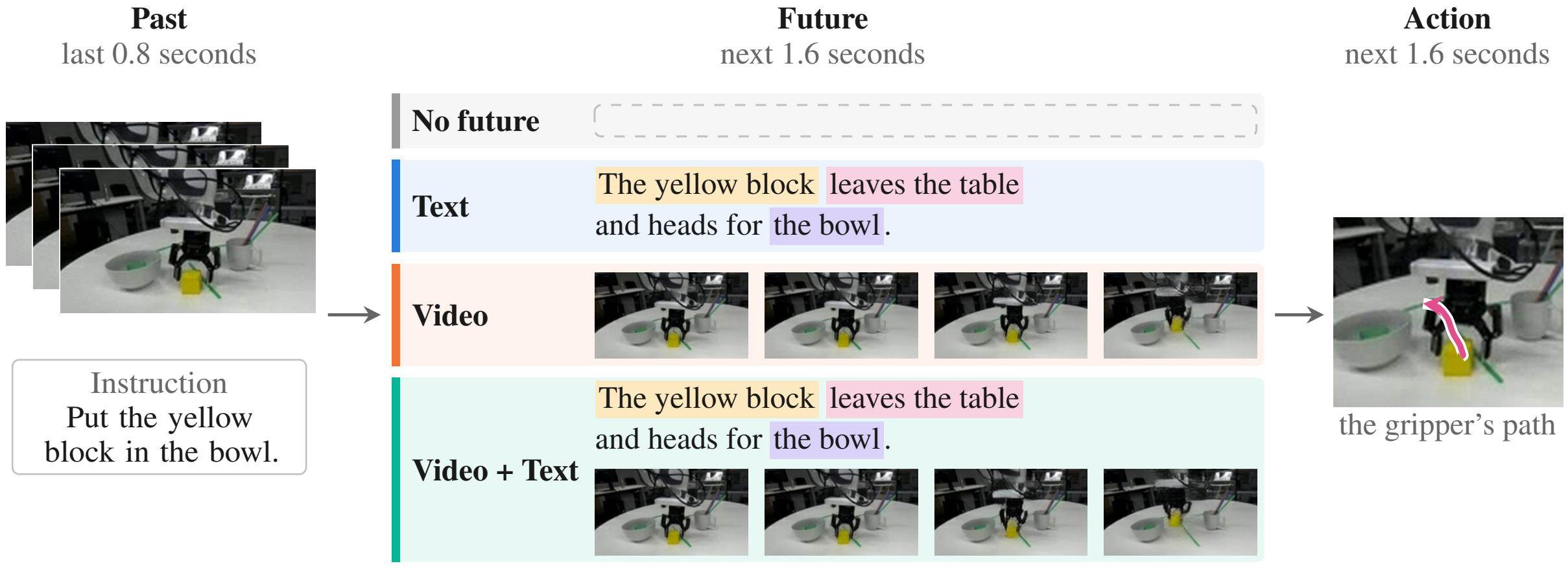}%
\caption{\textbf{The future can be shown, put into words, or both.} Our four models differ only in this.}
\label{fig:method}
\end{figure*}

\paragraph{Directing action with language.}
Language began as the instruction that a person gives a robot \citep{bisk-etal-2016-natural}.
With the knowledge that vision-language models learn from web data, robots can follow requests that never appear in their training data \citep{zitkovich2023rt2}.
How robots understand such words, including figures of speech, is a question of its own \citep{chang2026literally}.
Models then began to speak for themselves.
They break a task into skills that the robot already has \citep{ichter2023saycan,huang2023innermonologue}, state the current subtask \citep{sharma-etal-2022-skill,black2025pi05}, state the next motion \citep{belkhale2024rth}, and even write out their reasoning before acting \citep{zawalski2025ecot,geminirobotics2025er15}.
Recently, a world action model has also learned to write its plan as a program \citep{liu2026agenticwam}.
From the instruction to the next motion, all of these words tell the robot what to do.
We ask language a different question, which is what will happen in the world next.

\paragraph{Describing change with language.}
Saying clearly what happened is what language does best.
Research in natural language processing and computer vision has long trained models to describe each event in a video \citep{huang-etal-2020-multimodal,zhao2023lavila}, to say what changed between two images \citep{jhamtani-bergkirkpatrick-2018-learning,tan-etal-2019-expressing}, to follow how things move and change as a text unfolds \citep{dalvi-etal-2018-tracking}, and to foresee what happens next \citep{zellers-etal-2018-swag,lei-etal-2020-vlep,zellers-etal-2021-piglet}.
Language models can reason step by step in text \citep{wei2022cot} or in continuous vectors \citep{hao2025coconut}.
They have also been used as world models that work out in text how the state changes after an action \citep{wang-etal-2024-language}, and then plan with it \citep{hao-etal-2023-reasoning,gu2025webdreamer}.
The worlds they describe are mostly made of text themselves, such as a web page, a puzzle, or a running program \citep{fair2025cwm}.
We bring this ability into the physical world, where the future that the model describes guides the hand of a robot.

\section{Method}

What do showing the future and putting it into words each bring to robots?
To answer this question, we let the same model express the future either as video or as text.
We first describe how the model expresses the future as text (Section~\ref{sec:model}), then the text dataset that teaches it to do so (Section~\ref{sec:data}), and finally how we change the text to find out what really helps the model (Section~\ref{sec:variants}).

\begin{figure*}[t]
\centering
\input{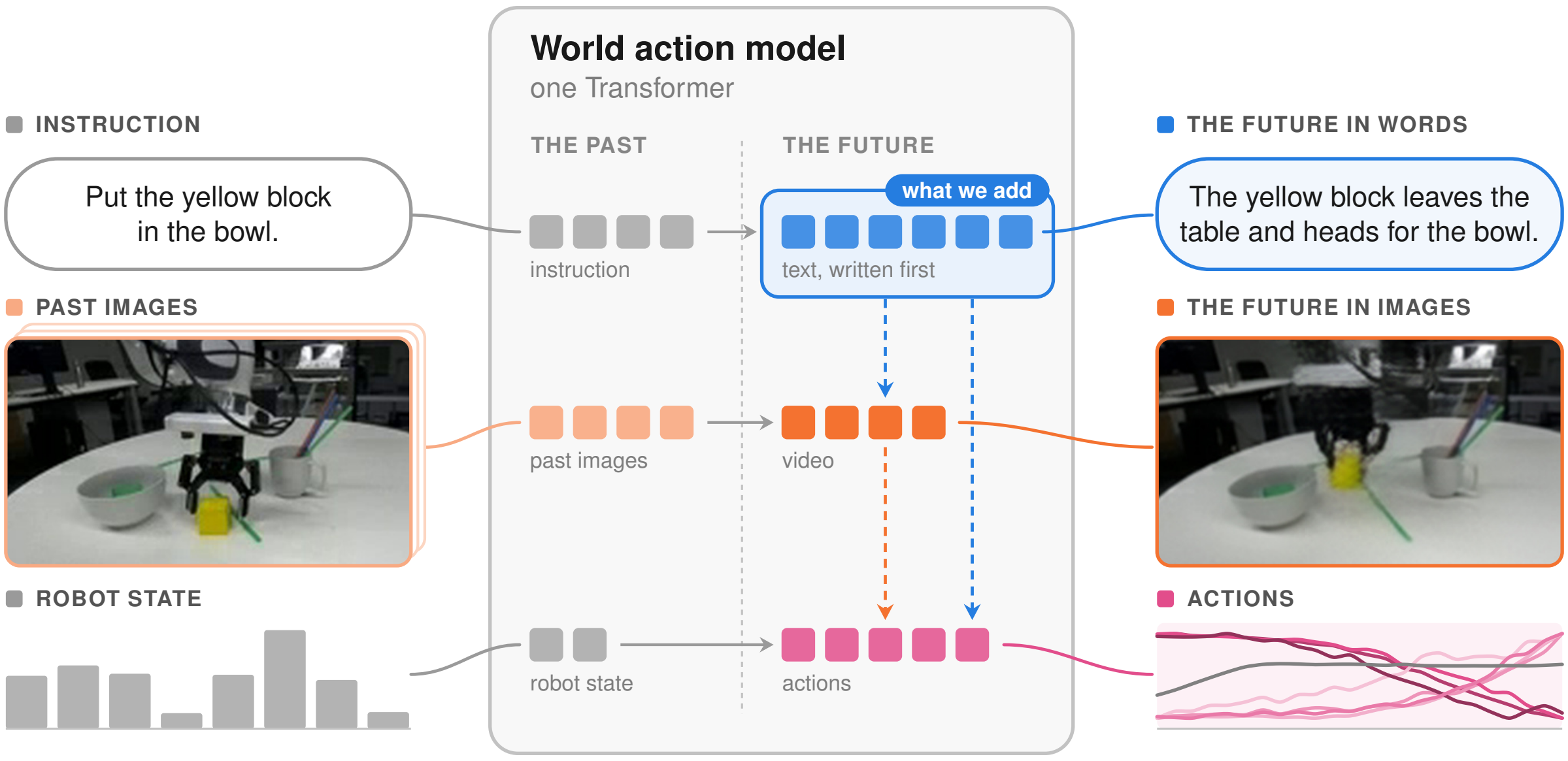}%
\caption{\textbf{We give language a place in the future.} We add text to the future, shown in blue. The model writes the text first and then generates video and actions together, and both read the text. Arrows point to the part that reads.}
\label{fig:network}
\end{figure*}

\subsection{A World Action Model That Expresses the Future as Text}
\label{sec:model}

\paragraph{Backbone.}
Following the design of GR00T~2 \citep{nvidia2026gr00t2}, we use the pretrained video generation model Cosmos-Predict2.5 \citep{nvidia2025cosmospredict25} as the backbone.
We add input and output layers for the robot state, the actions, and the text, and a single Transformer processes everything.
The model takes the camera images of the last 0.8 seconds, the robot state, and the task instruction, and outputs the actions for the next 1.6 seconds.
The actions start from random noise and are obtained in a few denoising steps.

\paragraph{Four ways to express the future.}
On this backbone we train four models, which differ in the future they output (Figure~\ref{fig:method}).
\begin{itemize}
\item \textbf{No future.} The model outputs only the actions.
\item \textbf{Text.} The model first writes a piece of text word by word, describing how the world may change over the next 1.6 seconds, and then generates the actions.
\item \textbf{Video.} The model generates the images of the next 1.6 seconds and the actions together from noise.
\item \textbf{Video + Text.} The model first writes the text and then, based on the text, generates the images and the actions together from noise.
\end{itemize}

Figure~\ref{fig:network} shows how text, video, and actions interact in the model.
The text comes first.
At each step, the Transformer reads the past and the words written so far and gives the next word.
Once the text is finished, it stays fixed and is read just like the past images, while the video and the actions are generated together from noise.
In every case, the actions are not visible when the future is predicted.
When the actions are generated, they read the features of the future through attention at every layer of the Transformer.
These features come from the images that are being generated or from the text that has already been written.
Text and video therefore play the same role in the model.

\paragraph{Training.}
Images and actions follow the training of the backbone, which learns to recover the true images and actions from noise \citep{lipman2023flow}.
Text is trained as in a language model, by learning to predict the next word.
The four models start from the same initial parameters and use the same robot data in the same order.

\begin{figure*}[t]
\centering
\input{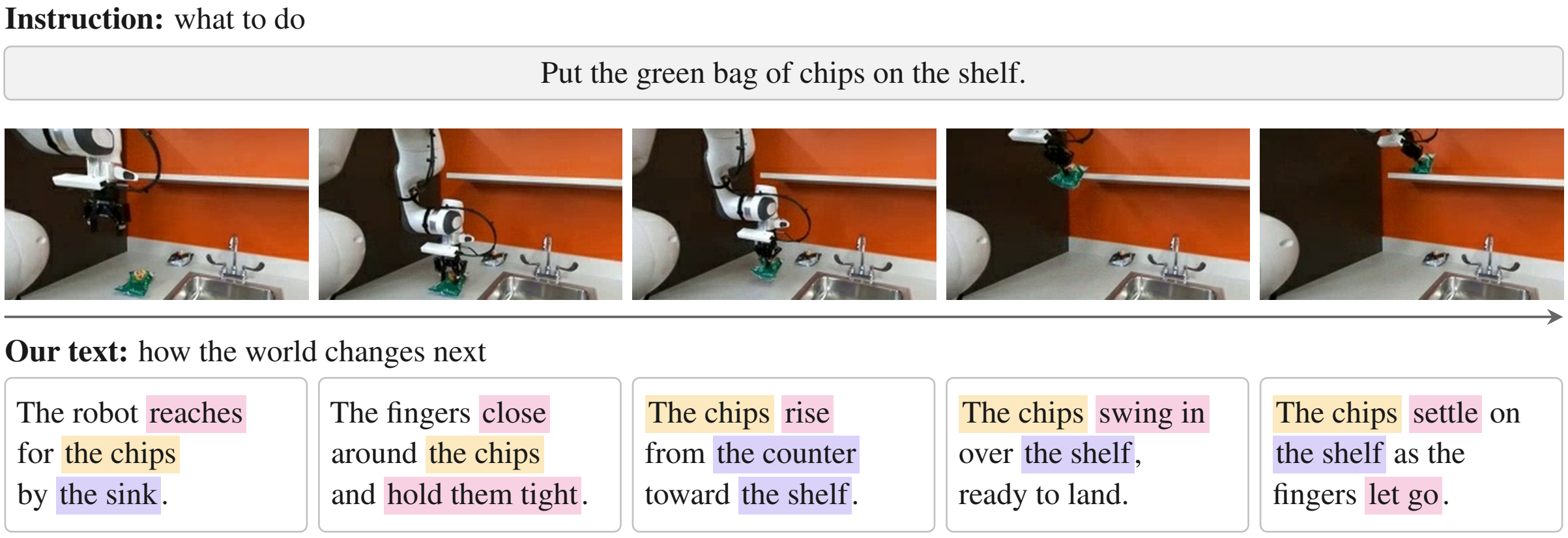}%
\caption{\textbf{From what to do to how the world changes.} An illustration along one recording. The instruction stays the same, while our text moves along and tells the \hl{cObj}{object}, the \hl{cMove}{change}, and the \hl{cGoal}{place}.}
\label{fig:dataset}
\end{figure*}

\subsection{A Text Dataset That Describes the Future}
\label{sec:data}

For the model to learn to express the future as text, the training data must contain text that describes the future.
DROID \citep{khazatsky2024droid} provides a task instruction for each recording but does not say what happens next at each moment along the way.
We therefore write one description about every 0.5 seconds for 58 thousand DROID recordings, each stating how the world changes over the next 1.6 seconds, for a total of about 1.78 million descriptions.
Figure~\ref{fig:dataset} illustrates how such text follows a recording.

The descriptions are written by the vision-language model Qwen3.8-Flash-Next \citep{qwen2026flashnext}.
It sees five moments within these 1.6 seconds of the real recording, each from three cameras, together with the motion measured from the robot's own records, which includes how far the gripper moves in each direction and whether the fingers close, open, or stay unchanged.
Each description says how the gripper moves, which object it approaches or leaves, and what it grasps, holds, or releases, and names the object and its color where possible.
The direction of motion and the change of the fingers follow the measurements.
For example, when a spoon in a recording leaves a bowl and heads for a red cup, the description is
\begin{quote}
\example{The gripper carries the spoon up and left from the bowl toward the red cup.}
\end{quote}

These descriptions are used only during training, as the target that the model learns to write.
At test time, the model has to write the text by itself and sees no annotation.

\subsection{Changing the Linguistic Properties of the Text}
\label{sec:variants}

To find out which properties of the text matter, we start from the model that expresses the future as text, change one aspect of the text at a time, retrain the model, and compare it with the original.
The three changes concern the content, the wording, and the representation of the text.
The first two are obtained by rewriting each description with Qwen3.8-Flash-Next.

\paragraph{Without direction words.}
We remove words for direction such as \example{forward}, \example{left}, and \example{down}, and keep the objects, the colors, and the changes of the fingers.
The example in Section~\ref{sec:data} becomes
\begin{quote}
\example{The gripper carries the spoon from the bowl toward the red cup.}
\end{quote}

\paragraph{Paraphrased.}
We keep the future and change only the wording.
Most of the rewritten descriptions take the tone of a command.
The example in Section~\ref{sec:data} becomes
\begin{quote}
\example{Lift the spoon up and left from the bowl to the red cup.}
\end{quote}
It sounds like a command but tells the same future, in which the spoon leaves the bowl for the red cup.

\begin{table*}[t]
\centering
\footnotesize
\setlength{\tabcolsep}{3.1pt}
\begin{tabular}{@{}lccccccccccccccc@{}}
\toprule
 & & \multicolumn{3}{c}{Difficulty} & \multicolumn{11}{c}{Ability} \\
\cmidrule(lr){3-5}\cmidrule(l){6-16}
Future & All & Simp. & Mod. & Comp. & Sem. & Spat. & Color & Afford. & Sort. & Conj. & Count. & Vague & Reor. & Size & Stack. \\
 & (120) & (64) & (39) & (17) & (60) & (29) & (26) & (12) & (12) & (8) & (7) & (7) & (6) & (6) & (6) \\
\midrule
No future    & 3.5  & 3.8  & 4.6  & 0.0 & 2.2  & 5.9  & 1.5  & 0.0 & 1.7 & 1.3  & 2.9  & 1.4  & 1.7 & 0.0  & 3.3 \\
Text         & 11.7 & 16.1 & 8.2  & 2.9 & 12.3 & 3.8  & 5.8  & 0.8 & 0.8 & \textbf{28.8} & 40.0 & 14.3 & 1.7 & 1.7  & 5.0 \\
Video        & 15.0 & 17.2 & 15.9 & 4.7 & 11.8 & 12.8 & 10.0 & 4.2 & 3.3 & 20.0 & 50.0 & 17.1 & \textbf{3.3} & 10.0 & \textbf{21.7} \\
Video + Text & \textbf{20.0} & \textbf{24.5} & \textbf{17.9} & \textbf{7.6} & \textbf{17.8} & \textbf{17.2} & \textbf{11.5} & \textbf{5.0} & \textbf{7.5} & 26.3 & \textbf{54.3} & \textbf{30.0} & \textbf{3.3} & \textbf{18.3} & 20.0 \\
\bottomrule
\end{tabular}
\caption{\textbf{Expressing the future as both video and text performs best.} Success rate (\%) on RoboLab, with task counts in parentheses. A task can test several abilities (Afford. is affordance, Conj. conjunction, Reor. reorientation).}
\label{tab:main}
\end{table*}

\paragraph{Continuous vectors.}
We use the pretrained text encoder umT5 \citep{chung2023unimax} to encode each description into a set of continuous vectors.
Instead of writing words one by one, the model generates these vectors from noise together with the actions.

\section{Experiments}

\subsection{Experimental Setup}

\paragraph{Training.}
All models are trained on DROID \citep{khazatsky2024droid}, a dataset of single-arm robot data collected in real environments that covers everyday manipulation in a wide variety of scenes.
We use 58 thousand recordings, each with camera images, a task instruction, and the robot's actions.
To see clearly whether expressing the future as text is effective in itself, all models start from the same video generation model and are trained directly on DROID.
GR00T~2 starts from the same video model and first pretrains it on more than 400 thousand hours of human and robot data \citep{nvidia2026gr00t2}.
We leave this step out and focus on what the way of expressing the future brings.
Along with the actions, the model that expresses the future as text also learns to write the descriptions of Section~\ref{sec:data}, the model that expresses it as video also learns to generate the images that follow, and the model that uses both learns both.
We hold out 200 recordings from training and use them in Section~\ref{sec:accuracy} to examine the text and the actions that the models produce.

\paragraph{Evaluation.}
We evaluate on the 120 simulated manipulation tasks of RoboLab \citep{yang2026robolab}.
We run each task 10 times and compare the success rate, which is the fraction of runs that complete the task.
RoboLab labels each task with its difficulty and the abilities it tests.
For example, semantic tasks require understanding what the objects are, as in \example{Put the cartons that can be recycled on the box}, and spatial tasks require understanding where objects are relative to one another, as in \example{Put the mustard in the right bin}.
In the tables below, differences between models are given in percentage points.

\begin{table*}[t]
\centering
\footnotesize
\setlength{\tabcolsep}{7.2pt}
\begin{tabular}{@{}lcccccc@{}}
\toprule
Comparison & All (120) & Better / worse & Simple (64) & Moderate (39) & Semantics (60) & Spatial (29) \\
\midrule
Text $-$ No future         & \signed{+8.2}   & 34 / 7  & \signed{+12.3}  & \signed{+3.6}  & \signed{+10.2} & \signed{-2.1} \\
Video $-$ No future        & \signed{+11.5}  & 44 / 5  & \signed{+13.4}  & \signed{+11.3} & \signed{+9.7}  & \signed{+6.9} \\
Video + Text $-$ No future & \signed{+16.5} & 51 / 2  & \signed{+20.8} & \signed{+13.3} & \signed{+15.7} & \signed{+11.4} \\
\midrule
Video $-$ Text             & \signed{+3.3}    & 31 / 18 & \signed{+1.1}    & \signed{+7.7}  & \signed{-0.5}   & \signed{+9.0} \\
Video + Text $-$ Video     & \signed{+5.0}    & 42 / 16 & \signed{+7.3}   & \signed{+2.1}   & \signed{+6.0}   & \signed{+4.5} \\
Video + Text $-$ Text      & \signed{+8.3}   & 43 / 9  & \signed{+8.4}   & \signed{+9.7}  & \signed{+5.5}  & \signed{+13.4} \\
\bottomrule
\end{tabular}
\caption{\textbf{Text and video each help, and they help more together.} Differences in success rate (percentage points). Better / worse counts the tasks on which the first model is better or worse than the second.}
\label{tab:pairs}
\end{table*}

\subsection{Showing the Future Is Not Putting It into Words, and the Two Work Best Together}

Table~\ref{tab:main} reports the success rates of the four models, and Table~\ref{tab:pairs} the differences between each pair.
Compared with predicting no future, expressing the future as text raises the success rate from 3.5\% to 11.7\%, a gain of 8.2 percentage points, with 34 of the 120 tasks getting better and 7 getting worse.
Expressing the future as video brings a gain of 11.5 percentage points.
Text alone, without generating a single image, thus obtains about 70\% of the gain from video.

The model that expresses the future as both video and text achieves the highest success rate of 20.0\%, which is 5.0 percentage points above video alone and 8.3 percentage points above text alone.
Video already shows the entire future scene, yet the model still performs better with text.
Showing the future is not the same as putting it into words, and the two complement each other.

\begin{table*}[t]
\centering
\footnotesize
\setlength{\tabcolsep}{4.0pt}
\begin{tabular}{@{}lccccccc@{}}
\toprule
 & Success & \multicolumn{6}{c}{Difference from the original text} \\
\cmidrule(l){3-8}
Text & rate (\%) & All (120) & Better / worse & Simple (64) & Moderate (39) & Semantics (60) & Spatial (29) \\
\midrule
Original                & 11.7 & -- & -- & -- & -- & -- & -- \\
Without direction words & 9.0  & \signed{-2.7}  & 13 / 27 & \signed{-3.4}   & \signed{-1.3} & \signed{-4.8}  & \signed{+5.2} \\
Paraphrased             & 11.4 & \signed{-0.3}  & 19 / 19 & \signed{-2.0}   & \signed{+2.8} & \signed{-2.2}  & \signed{+5.9} \\
Continuous vectors      & 4.3  & \signed{-7.3} & 6 / 34  & \signed{-10.5} & \signed{-4.1} & \signed{-7.2} & \signed{-0.7} \\
\bottomrule
\end{tabular}
\caption{\textbf{The content of the text matters, and words work better than continuous vectors.} Three changes to the text, compared with the original text in percentage points, with the number of tasks in parentheses.}
\label{tab:variants}
\end{table*}

\subsection{Text Helps as Much as Video on Semantic Tasks, While Spatial Tasks Call for Video}
\label{sec:types}

\begin{figure}[t]
\centering
\begin{tikzpicture}[x=0.2cm,y=1cm,font=\footnotesize,text=cInk]
  \foreach \v in {-5,5,10,15,20} \draw[cGrid,line width=0.4pt] (\v,0.42) -- (\v,-3.72);
  \draw[cSub,line width=0.6pt] (0,0.42) -- (0,-3.72);
  \foreach \v/\l in {-5/{--5},0/0,5/+5,10/+10,15/+15,20/+20} \node[anchor=base,inner sep=0,text=cSub] at (\v,-4.02) {\l};
  \node[anchor=base,inner sep=0,text=cSub] at (7.5,-4.42) {Gain in success rate (percentage points)};
  \foreach \y/\n/\k in {0/All tasks/120,-1.28/Semantic/60,-2.56/Spatial/29}
    \node[anchor=west,inner sep=0,align=left] at (-15.6,\y-0.36) {\textbf{\n}\\[-1pt]\textcolor{cSub}{\k\ tasks}};
  \foreach \y in {-1.0,-2.28} \draw[cGrid,line width=0.4pt] (-15.6,\y) -- (22.6,\y);
  \foreach \y/\c/\m/\a/\b in {
      0/cText/8.2/4.3/12.3, -0.36/cVideo/11.5/7.6/15.8, -0.72/cBoth/16.5/12.0/21.4,
      -1.28/cText/10.2/4.7/16.3, -1.64/cVideo/9.7/4.3/15.8, -2.00/cBoth/15.7/9.5/22.2,
      -2.56/cText/-2.1/-7.2/2.1, -2.92/cVideo/6.9/1.0/13.8, -3.28/cBoth/11.4/4.5/18.6}{
    \draw[\c,line width=1.3pt,line cap=round] (\a,\y) -- (\b,\y);
    \draw[white,line width=0.8pt,fill=\c] (\m,\y) circle [radius=2.7pt];
  }
  \foreach \x/\c/\n in {-9.2/cText/Text,-3.0/cVideo/Video,4.2/cBoth/Video + Text}{
    \fill[\c] (\x,0.78) circle [radius=2.4pt];
    \node[anchor=base west,inner sep=0] at (\x+0.8,0.7) {\n};
  }
\end{tikzpicture}%
%
\caption{\textbf{Text helps as much as video on semantic tasks, and the two help most together.} Gain over predicting no future, with 95\% confidence intervals.}
\label{fig:gains}
\end{figure}
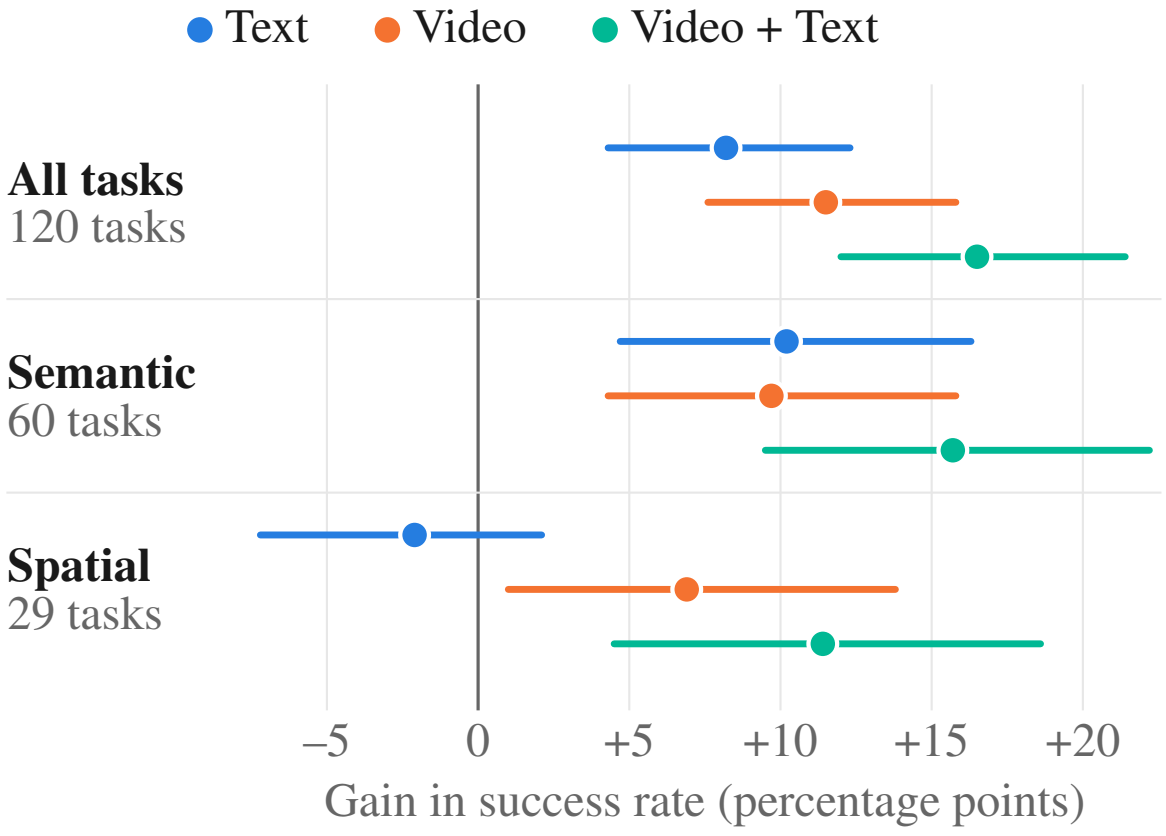

Table~\ref{tab:main} lists the success rates of the four models on each type of task, and Table~\ref{tab:pairs} gives the differences on the types with more tasks.
Figure~\ref{fig:gains} shows the gains over predicting no future.
On semantic tasks, text raises the success rate by 10.2 percentage points and video by 9.7, which is nearly the same, and combining them adds another 6.0 over video alone.
Simple tasks show the same pattern, where text brings 12.3 percentage points, video brings 13.4, and combining them adds another 7.3.

On spatial tasks, text brings no gain, while video brings 6.9 percentage points.
On moderate tasks, video brings 11.3 percentage points, while the gain from text is smaller, at 3.6.
The help from text is thus concentrated on semantic and simple tasks, while the help from video is broader.
When the two are combined, the gain over video alone is also clearest on these two types of tasks.

\begin{table*}[t]
\centering
\footnotesize
\setlength{\tabcolsep}{5.5pt}
\begin{tabular}{@{}lcccccccc@{}}
\toprule
 & Matching & \multicolumn{3}{c}{Arm error} & \multicolumn{3}{c}{Finger error (\%)} & RoboLab \\
\cmidrule(lr){3-5}\cmidrule(lr){6-8}
Model & words (\%) & Own & True & Other & Own & True & Other & success rate (\%) \\
\midrule
No future                     & --   & 0.142 & --    & --    & 10.5 & --  & --   & 3.5 \\
Text                          & 45.3 & 0.145 & 0.125 & 0.144 & 9.7  & 5.5 & 11.3 & 11.7 \\
Video                         & --   & 0.165 & --    & --    & 10.0 & --  & --   & 15.0 \\
Video + Text                  & 45.2 & 0.160 & 0.146 & 0.164 & 9.5  & 6.1 & 10.7 & 20.0 \\
\midrule
Text, without direction words & 51.6 & 0.143 & 0.138 & 0.144 & 9.7  & 5.6 & 11.4 & 9.0 \\
Text, paraphrased             & 31.8 & 0.142 & 0.127 & 0.143 & 9.4  & 5.6 & 10.9 & 11.4 \\
Text, continuous vectors      & --   & 0.154 & --    & --    & 10.7 & --  & --   & 4.3 \\
\bottomrule
\end{tabular}
\caption{\textbf{More accurate text leads to more accurate actions.} Arm error is the mean error of the joint actions, which are scaled to between $-1$ and $1$, and finger error is the fraction of wrong decisions to open or close. The actions read the text that the model writes on its own (Own), the true text (True), or the text of another moment (Other). The models without direction words and with paraphrased text are compared with the rewritten text.}
\label{tab:accuracy}
\end{table*}

\begin{figure*}[t]
\centering
\begin{tikzpicture}[x=1cm,y=1cm,font=\footnotesize,text=cInk,
    ax/.style={cSub,anchor=base,inner sep=0,font=\scriptsize},
    ttl/.style={anchor=base west,inner sep=0,font=\footnotesize}]
  \node[ttl,font=\small\bfseries] at (0,5.24) {Where to go};
  \node[ttl,font=\small\bfseries] at (8.75,5.24) {Hold on or let go};
  \foreach \x/\a/\b in {0/{The text says left}/{The text says right},8.75/{The text says carry}/{The text says release}}{
    \fill[cA] (\x+0.09,4.86) circle [radius=2.4pt]; \node[ttl] at (\x+0.26,4.77) {\a};
    \fill[cB] (\x+0.09,4.49) circle [radius=2.4pt]; \node[ttl] at (\x+0.26,4.40) {\b};
  }
  \begin{scope}[shift={(4.24,0)},x=0.14cm,y=0.0165cm]
    \foreach \v in {-30,-20,-10,10,20} \draw[cGrid,line width=0.4pt] (\v,-3) -- (\v,243);
    \draw[cSub,line width=0.6pt] (0,-3) -- (0,243);
    \newcommand{\pr}[3]{\draw[cAxis,line width=0.25pt] (#1,#3) -- (#2,#3); \fill[cA] (#1,#3) circle [radius=0.75pt]; \fill[cB] (#2,#3) circle [radius=0.75pt];}
    \input{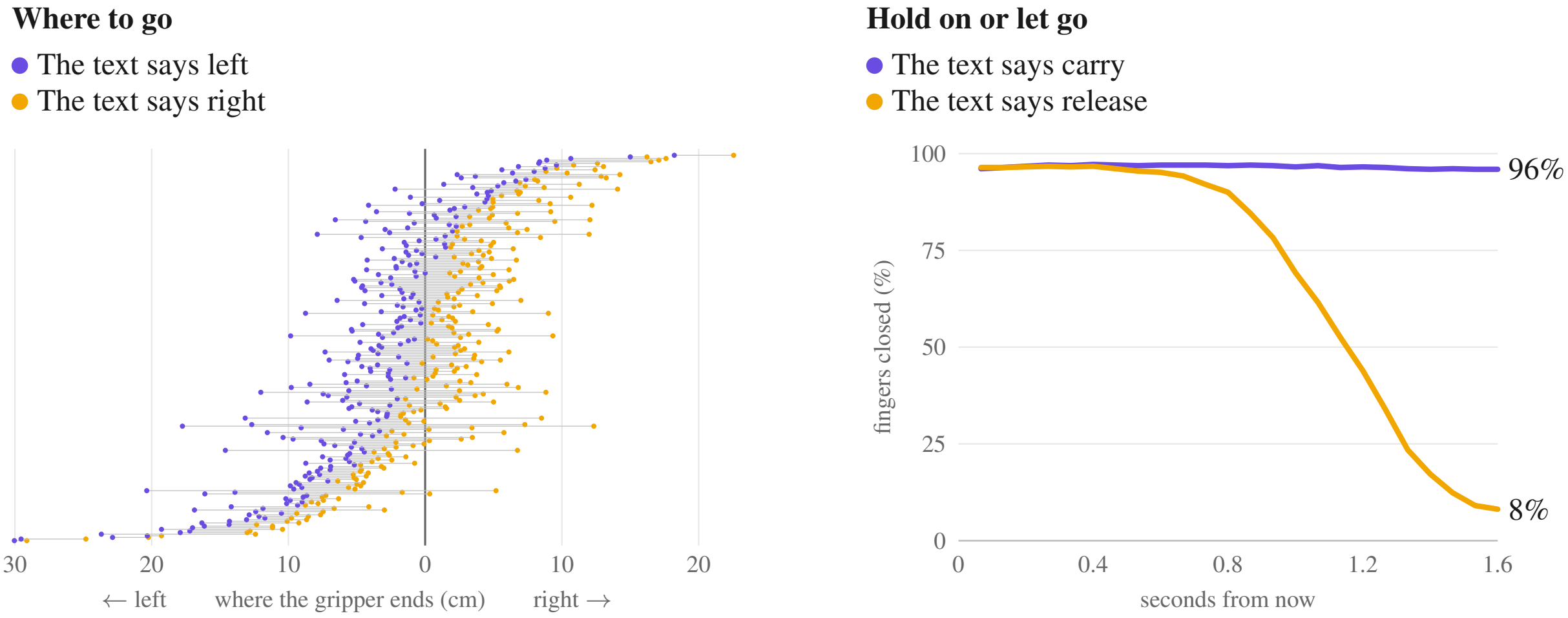}
    \foreach \v/\l in {-30/30,-20/20,-10/10,0/0,10/10,20/20} \node[ax] at (\v,-19.4) {\l};
    \node[ax] at (-5,-41.2) {$\leftarrow$ left\qquad where the gripper ends (cm)\qquad right $\rightarrow$};
  \end{scope}
  \begin{scope}[shift={(9.7,0)},x=3.45cm,y=0.0396cm]
    \foreach \v in {0,25,50,75,100} {\draw[cGrid,line width=0.4pt] (0,\v) -- (1.6,\v); \node[ax,anchor=east] at (-0.035,\v) {\v};}
    \draw[cAxis,line width=0.5pt] (0,0) -- (1.6,0);
    \foreach \v in {0,0.4,0.8,1.2,1.6} \node[ax] at (\v,-8.1) {\v};
    \draw[cA,line width=1.6pt,line cap=round,line join=round] plot coordinates {(0.0667,96.09) (0.1333,96.41) (0.2000,96.72) (0.2667,97.03) (0.3333,96.88) (0.4000,97.19) (0.4667,97.03) (0.5333,96.88) (0.6000,97.03) (0.6667,97.03) (0.7333,97.03) (0.8000,96.88) (0.8667,97.03) (0.9333,96.88) (1.0000,96.56) (1.0667,96.88) (1.1333,96.41) (1.2000,96.56) (1.2667,96.41) (1.3333,96.09) (1.4000,95.94) (1.4667,96.09) (1.5333,95.94) (1.6000,95.94)};
    \draw[cB,line width=1.6pt,line cap=round,line join=round] plot coordinates {(0.0667,96.41) (0.1333,96.41) (0.2000,96.56) (0.2667,96.72) (0.3333,96.56) (0.4000,96.72) (0.4667,96.09) (0.5333,95.47) (0.6000,95.16) (0.6667,94.22) (0.7333,92.03) (0.8000,90.00) (0.8667,84.53) (0.9333,78.28) (1.0000,69.22) (1.0667,61.56) (1.1333,52.50) (1.2000,43.91) (1.2667,33.91) (1.3333,23.44) (1.4000,17.19) (1.4667,12.34) (1.5333,9.06) (1.6000,8.12)};
    \node[anchor=west,inner sep=0] at (1.63,96) {96\%};
    \node[anchor=west,inner sep=0] at (1.63,8.1) {8\%};
    \node[ax] at (0.8,-17.2) {seconds from now};
  \end{scope}
  \node[ax,rotate=90] at (9.0,1.98) {fingers closed (\%)};
\end{tikzpicture}%
%
\caption{\textbf{What the model writes is what it does.} We change only the text at the same moment. Left, where the gripper ends after 1.6 seconds, relative to where it starts, at 240 moments, one in each row. Right, how often the fingers are closed, at 160 moments at which the gripper holds an object.}
\label{fig:follow}
\end{figure*}

\subsection{What Matters Is What the Text Says, and Words Work Better Than Continuous Vectors}

Table~\ref{tab:variants} compares the three changes to the text.
Removing the direction words lowers the success rate by 2.7 percentage points.
Paraphrasing, which tells the same future in other words, changes it by only 0.3 percentage points, with 19 of the 120 tasks getting better and 19 getting worse.
Switching to continuous vectors lowers it by 7.3 percentage points to 4.3\%, close to the 3.5\% of predicting no future.
What matters is therefore the future that the text tells, including the direction of motion, not whether it sounds like a command.
Writing this content in words first also helps more than encoding it as continuous vectors generated together with the actions.

The three changes also affect different types of tasks differently.
The loss from removing direction words comes mainly from semantic tasks, which drop by 4.8 percentage points.
Continuous vectors, in contrast, lead to clear drops on simple, moderate, and semantic tasks.
On spatial tasks, both removing direction words and paraphrasing score 5 to 6 percentage points above the original text, but none of the text variants differs clearly from predicting no future.
This is consistent with Section~\ref{sec:types}, where spatial tasks rely mainly on video.

In the reasoning of language models, replacing text with continuous vectors works better on logic tasks that require search and worse on math problems \citep{hao2025coconut}.
In our experiments, a future written in words is more useful for robot actions.

\subsection{The More Accurately the Future Is Described, the More Accurate the Actions}
\label{sec:accuracy}

Finally, we directly examine the text and the actions that the models produce on recordings held out from training (Table~\ref{tab:accuracy}).
Compared word by word, 45.3\% of the words written by the model that expresses the future as text are the same as in the true description.
The same event can be described in many ways, so text that does not match word for word may still have the right meaning.

We then replace the text that the model writes with the true text, and the actions become more accurate.
The error in opening and closing the fingers falls from 9.7\% to 5.5\%, and the arm error drops by about 14\%.
When we use the text of another moment instead, the finger error rises to 11.3\%, while the arm error barely changes.
This shows that the actions read what the text says, and that more accurate text leads to more accurate actions, with the fingers affected the most.

What the model writes is what it does.
At the same moment, we change only the text and look at the actions that the model generates (Figure~\ref{fig:follow}).
Changing \example{left} to \example{right} moves the place where the gripper ends by 6.1 centimeters on average, and at every one of the 240 moments the gripper ends farther to the left when the text says left.
The fingers follow the text as well.
With an object in the gripper, the fingers are still closed after 1.6 seconds in 96\% of the cases when the text says that the gripper carries the object, but in only 8\% when it says that the gripper releases it.
The actions keep following the text even when the model also generates video, where the gripper ends farther to the left at 237 of the 240 moments, and the fingers are still closed in 95\% and 20\% of the cases.
The text tells the robot both where to go and whether to hold on or let go.

Across different models, however, a smaller action error does not mean that tasks are completed better.
The model that predicts no future has the smallest arm error but the lowest success rate, while the model that expresses the future as video has the largest arm error but a much higher success rate.

\subsection{The Two Also Work Best Together on a Real Robot}
\label{sec:real}

\begin{figure}[t]
\centering
\input{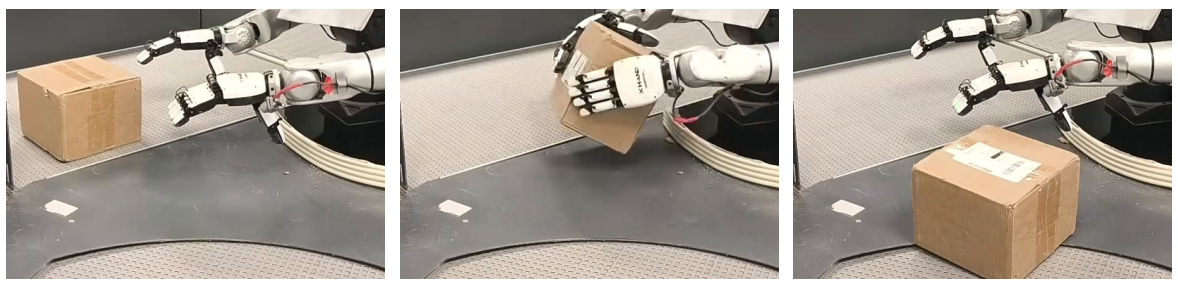}%
\caption{\textbf{Turning a box over.} The real robot turns the box until its label faces up.}
\label{fig:real}
\end{figure}

\begin{table}[t]
\centering
\footnotesize
\setlength{\tabcolsep}{3.2pt}
\begin{tabular}{@{}lcccc@{}}
\toprule
Task & No future & Text & Video & Video + Text \\
\midrule
Move & 30 & 60 & 80 & \textbf{100} \\
Turn over & 10 & 30 & 30 & \textbf{40} \\
Catch while moving & 20 & 50 & 80 & \textbf{100} \\
\midrule
Average & 20 & 47 & 63 & \textbf{80} \\
\bottomrule
\end{tabular}
\caption{\textbf{On a real robot, too, showing the future and putting it into words work best together.} Success rate (\%), 10 trials each.}
\label{tab:real}
\end{table}

We end by taking our central question to a real robot with two arms (Figure~\ref{fig:real}).
What do showing the future and putting it into words each bring?
We train the same four models on data from this robot and ask them to handle packages in three tasks, moving an object, turning it over, and catching it while it moves on a belt.

The results agree with those in simulation (Table~\ref{tab:real}).
Text alone raises the average success rate from 20\% to 47\%, video alone reaches 63\%, and the model that both shows the future and puts it into words is the best on all three tasks, with 80\% on average.
Catching a moving object shows most clearly what foreseeing the future is for.
The hand has to go not to where the object is but to where it will be, and the success rate rises from 20\% without any future to 100\% with both.

\section{Conclusion}

World action models have always foreseen the future in images, and we let them learn to put it into words.
With text alone, the model obtains most of the gain that video brings, and the model that both shows the future and puts it into words performs best.
What really helps is what the text says.
The more accurately it describes the future, the more accurate the actions.
A future in words is also one that people can read.
By changing the words, they can change how the robot acts.
Video lets robots see what the world will look like, and language lets them understand what happens in it.
Language used to tell robots what to do, and now it can also tell them how the world will change.

\section*{Limitations}

Our work leaves several questions open.
Robot recordings usually come with a single task instruction and rarely with words about what happens in them.
Our 1.78 million descriptions are written by a vision-language model, so they are only as accurate as what this model understands from the images.
Since more accurate text leads to more accurate actions, better descriptions may help even more.
Language also has things that it cannot say well.
That a spoon is heading for the bowl takes one sentence, but how hard to hold it, or what shape a cloth will fold into, is difficult to put into words.
Which futures are best said, and which have to be seen or felt, is still an open question.
There is also rarely just one future.
At the same moment, a person nearby may reach out to help or may take the bowl away, while today's world action models show or describe only one of these at a time.
The futures that they foresee are also close at hand, and our text describes the next 1.6 seconds, such as a spoon leaving the table.
Language can reach much further, to the spoon scooping up the cereal and the cereal landing in the bowl, and a longer future in words may guide a robot through a whole task.
Finally, robots are mostly instructed in English, and our text is in English as well.
Languages differ in how they describe motion and direction, and which of them describes the future best is an interesting question.

\section*{Ethical Considerations}

A future written in words lets people see what a robot expects to happen before it acts.
Being easy to read does not make it correct, as a fluent sentence can still describe the wrong future, so it should not replace safety measures on the robot itself.
Changing the words changes what the robot does.
This makes a robot easier to correct, and it also means that who can change these words needs care.

\section*{Acknowledgments}

This work was supported in part by the National Natural Science Foundation of China (NSFC) under Grant Nos. 62676209 and 62176134, and by Beijing Municipal Science \& Technology Commission No. Z251100004625090.

\bibliography{references}

\end{document}